\documentclass[11pt]{article}
\usepackage[a4paper,margin=2.2cm,headheight=14pt,headsep=0.4cm]{geometry}
\usepackage[english]{babel}
\usepackage[T1]{fontenc}
\usepackage{lmodern}
\usepackage{microtype}
\usepackage{amsmath,amssymb,bm}
\usepackage{booktabs}
\usepackage{graphicx}
\usepackage{xcolor}
\usepackage[skins]{tcolorbox}
\usepackage[font=small,labelfont={bf,color=labblue},labelsep=period]{caption}
\usepackage{titlesec}
\usepackage{fancyhdr}
\usepackage{tikz}
\usepackage{hyperref}
\usepackage{dblfloatfix}   % allows [b] placement for figure*
\usepackage{tcolorbox}
\tcbuselibrary{skins}

\definecolor{labblue}{RGB}{0,51,102}
\definecolor{lightblue}{RGB}{238,244,252}

\newcommand{\univlogo}{%
  \IfFileExists{ifsc_usp_nobackground.png}%
    {\includegraphics[height=1.2cm]{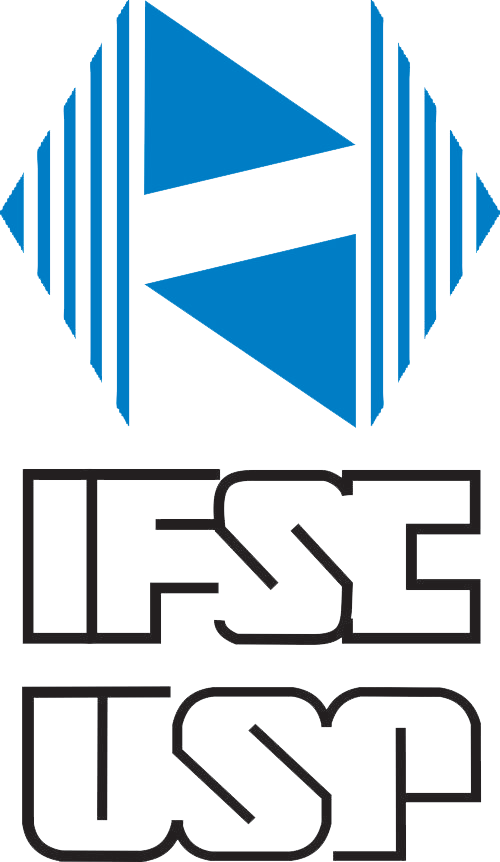}}%
    {\textcolor{labblue!25}{\rule{2.2cm}{0.65cm}}}%
}
\newcommand{\lablogo}{%
  \IfFileExists{LABEFAR_nobg.png}%
    {\includegraphics[height=1.0cm]{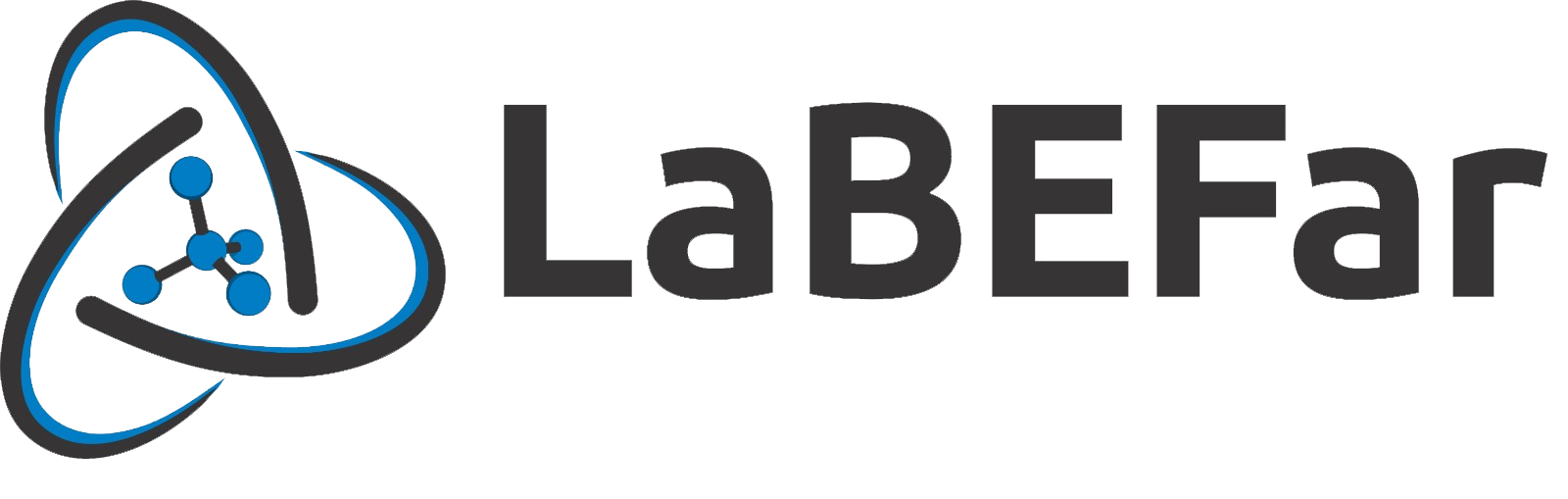}}%
    {\textcolor{labblue!25}{\rule{2.2cm}{0.65cm}}}%
}

\renewcommand{\headrulewidth}{0.4pt}
\renewcommand{\headrule}{%
  \hbox to\headwidth{\color{labblue}\leaders\hrule height \headrulewidth\hfill}}

\titleformat{\section}
  {\color{labblue}\normalfont\large\bfseries\raggedright}{\thesection}{0.6em}{}
\titleformat{\subsection}
  {\color{labblue}\normalfont\normalsize\bfseries\raggedright}{\thesubsection}{0.6em}{}
\titleformat{\subsubsection}
  {\color{labblue}\normalfont\normalsize\bfseries\raggedright}{\thesubsubsection}{0.6em}{}

\titlespacing*{\section}{0pt}{1.2ex plus .3ex minus .2ex}{0.6ex plus .2ex}
\titlespacing*{\subsection}{0pt}{1.0ex plus .2ex minus .2ex}{0.4ex plus .1ex}

\newlength{\phw}

\hypersetup{
  colorlinks=true,
  linkcolor=labblue,
  citecolor=labblue,
  urlcolor=labblue,
  pdftitle={Lightweight Transformer Autoencoders Efficiently Compress 3D Molecular Structures},
  pdfauthor={Alex Souza Carvalho, Alessandro S. Nascimento}
}

\begin{document}

% ============================================================
%  FULL-WIDTH FRONT MATTER
% ============================================================
\twocolumn[{%
  \begin{center}
    {\LARGE\bfseries\color{labblue} Lightweight Transformer Autoencoders Efficiently Compress 3D Molecular Structures}\\[0.6em]
    {\large Alex Souza Carvalho\textsuperscript{1}, Alessandro S. Nascimento\textsuperscript{1}}\\[0.3em]
    {\small
      \textsuperscript{1}São Carlos Institute of Physics, University of São Paulo, Brazil.}\\[0.2em]
    {\small \texttt{\{alex98sc,asnascimento\}@usp.br}}
  \end{center}

  \vspace{0.4em}
  \begin{tcolorbox}[enhanced,
                    colback=lightblue,colframe=labblue,
                    boxrule=0.8pt,arc=3pt,
                    left=10pt,right=10pt,top=8pt,bottom=8pt]

    % ---- Abstract text ----
    \textbf{Abstract.} Diffusion models have emerged as central pillars in structural biology and computational chemistry, underpinning state-of-the-art pipelines for \emph{de novo} 3D molecular design and structure-based generative modeling. While many generative systems rely on $SE(3)$-equivariant graph neural networks for molecular generation, recent Latent Diffusion Model (LDM) architectures have demonstrated that unconstrained, Transformer-based networks operating over continuous latent spaces can achieve competitive generative performance. Such two-stage frameworks typically pair a high-capacity Variational Autoencoder (VAE) with an accompanying Diffusion Transformer (DiT). Drawing inspiration from the paradigm of Small Language Models (SLMs), rooted in targeted parameter reduction to yield competitive representational capability at lower computational cost, we investigate the parameter and dimensional ablation of the open LDM molecular generator All-atom Diffusion Transformer (ADiT). We construct a controlled hierarchy of ablated VAE configurations, reducing model depth, hidden dimensions, and continuous latent channel bottlenecks down to compact variants of 6.5M and 1.65M parameters. When evaluated on QM9 small molecules and MP20 crystals, our results reveal that an $8\times$ parameter reduction in the VAE backbone (6.5M parameters) preserves near-perfect reconstruction and achieves downstream crystal generation validity virtually identical to that of the 51M-parameter baseline. In conclusion, we show that even shallow transformer-based VAE models are highly efficient at three-dimensional molecular representation, enabling fast and lightweight molecular generative pipelines.

    % ---- Keywords ----
    \par\vspace{0.6em}
%    {\color{labblue!55}\rule{\linewidth}{0.3pt}}
    \par\vspace{0.5em}
    
    % ---- Logos and corresponding author ----
    \par\vspace{0.7em}
    {\color{labblue!55}\rule{\linewidth}{0.3pt}}
    \par\vspace{0.4em}
    \noindent
    \begin{minipage}[c]{0.62\linewidth}
      \small\textbf{Correspondence:}~Alessandro S. Nascimento \\
      \href{mailto:asnascimento@ifsc.usp.br}{\texttt{asnascimento@ifsc.usp.br}}
    \end{minipage}%
    \hfill
    \begin{minipage}[c]{0.34\linewidth}
      \raggedleft\univlogo\hspace{0.6em}\lablogo
    \end{minipage}
    \par\vspace{0.2em}
  \end{tcolorbox}
  \vspace{0.6em}
}]

% ============================================================
%  Introduction
% ============================================================
\section{Introduction}

The convergence of deep learning and structural molecular biology has profoundly transformed molecular design. For decades, computational drug discovery and structural biology relied primarily on docking algorithms, force-field optimization, and stochastic conformational searches to identify small molecules complementary to macromolecular targets. Notable examples of clinically approved drugs developed with such computational methods include Captopril, Dorzolamide, and Saquinavir \cite{talele_successful_2010}.

Due to its computational speed, ligand docking remains a cornerstone tool for structure-based virtual screening, and large-scale docking of purchasable compounds, in particular, has shown increasing success rates across diverse targets (e.g., \cite{Lyu2019, Alon2021}). However, given the ever-increasing size of purchasable libraries, systematic docking-based exploration of trillions of compounds is computationally prohibitive and highly inefficient \cite{Liu2025}. The advent of 3D geometric deep learning enables an alternative paradigm, moving beyond the brute-force screening of pre-enumerated virtual libraries toward generative sampling over learned chemical distributions, thereby yielding novel chemical matter tailored to complex biophysical constraints.

Central to this new approach is the design and training of molecular generative models that act as effective samplers of the target chemical space. In structure-based drug design (SBDD), generating a candidate ligand for a designated protein binding pocket requires satisfying intricate spatial complementarity, hydrogen-bonding networks, and steric constraints~\cite{peng2022pocket2mol,schneuing2022diffsbdd}. Most advanced target-conditioned pipelines (e.g., TargetDiff~\cite{guan2023targetdiff}, DiffSBDD~\cite{schneuing2022diffsbdd}) intrinsically depend on 3D geometric generative formulations capable of modeling coordinate probability densities alongside discrete elemental categories. In this context, the recent paradigm in 3D molecular generation has been dominated by $SE(3)$-equivariant graph neural networks (GNNs)~\cite{satorras2021egnn,hoogeboom2022equivariant,xu2023geoldm}. By encoding rotational and translational equivariance directly into the network's internal representations, equivariant GNNs are able to intrinsically capture these spatial symmetries. Nonetheless, this architectural constraint may come at the expense of simpler, more generalizable, and more scalable architectures. 

A notable advance in this field was recently introduced by Joshi and coworkers with their \textit{All-atom Diffusion Transformer} (ADiT)~\cite{joshi2025adit}. The authors showed that \textit{vanilla} transformers provide an efficient architecture for encoding and decoding three-dimensional molecular structures, while generative capability is achieved via a latent diffusion model (LDM)~\cite{peebles2023dit} based on flow matching~\cite{lipman2023flow,albergo2023building}. ADiT achieved state-of-the-art performance across both non-periodic molecular and periodic crystal domains, demonstrating that a transformer-based self-attention model can internalize complex physical symmetries directly from data and leverage latent-space encoding to unify diverse molecular representations \cite{joshi2025adit}.

ADiT relies on a two-stage latent formulation: a 51M-parameter variational autoencoder (VAE) is trained to compress 3D structures into per-atom continuous latent-space representations, after which a 130M-parameter Diffusion Transformer (DiT) learns to synthesize novel structures by sampling latents through an iterative denoising process. 

Inspired by the small language model (SLM) paradigm~\cite{zhang2024tinyllama,abdullah2024slm_survey}, we hypothesized that lightweight transformer models could be powerful enough to compress and decompress structural molecular information, resulting in faster training and inference alongside lower compute requirements, thereby making these models more accessible.  

In this work, we investigate the scaling behavior of ADiT's VAE, assessing whether the autoencoder module can be meaningfully downscaled without degrading subsequent generative performance. To this end, we introduce an architectural ablation ladder that reduces the ADiT VAE from its 51M-parameter (default) baseline down to approximately 6.5M (VAE-A) and 1.65M (VAE-B) regimes, while simultaneously exploring contractions in latent dimensionality ($d_x = 8 \rightarrow d_x = 4 \rightarrow d_x = 2$) and evaluating downstream generation when paired with the fixed-size baseline DiT. We observed that an eight-fold reduction in VAE parameters (to 6.5M) preserves reconstruction fidelity, matching the 51M baseline in downstream crystal generation validity, whereas further compression to 1.65M parameters or a $d_x=2$ latent bottleneck causes sharp degradation. Notably, pairing a downsized VAE with an intermediate bottleneck of $d_x = 4$ improves non-periodic molecular validity from 82.3\% to 90.6\% compared to $d_x=8$.

\section{Methods}
\label{sec:methodology}

\subsection{Variational Autoencoder Architecture Overview}
An atomic system of $N$ atoms is represented as $\mathbf{S} = (\mathbf{R}, \mathbf{A}, \mathbf{L}, \mathbf{F})$, where $\mathbf{R} \in \mathbb{R}^{3 \times N}$ denotes Cartesian coordinates, $\mathbf{A} \in \{1, \dots, C\}^N$ represents discrete elemental types, and both $\mathbf{L} \in [0,1)^{3 \times N}$ and $\mathbf{F} \in \mathbb{R}^{3 \times 3}$ specify the fractional coordinates and periodic lattice unit cell, respectively.

The Variational Autoencoder (VAE) maps $\mathbf{S}$ into a per-atom continuous latent matrix:
\begin{equation}
    \mathbf{Z} \in \mathbb{R}^{N \times d_x}, \quad \mathbf{Z} \sim q_\phi(\mathbf{Z} \mid \mathbf{S}) = \mathcal{N}\left(\bm{\mu}_\phi(\mathbf{S}), \bm{\Sigma}_\phi(\mathbf{S})\right),
\end{equation}
where $d_x$ is the latent bottleneck dimension. The autoencoder comprises an all-atom Transformer Encoder $e_\phi$, a projection layer to mean and log-variance $\bm{\mu}, \log \bm{\sigma}^2 \in \mathbb{R}^{N \times d_x}$, and a Transformer Decoder $d_\psi$ reconstructing the atomic characteristics $\hat{\mathbf{S}}$:
\begin{equation}
    \hat{\mathbf{S}} = d_\psi(\mathbf{Z}).
\end{equation}

The VAE objective combines atom-type cross-entropy, coordinate mean squared error, and Kullback-Leibler (KL)~\cite{kullback1951kullback} divergence to regularize the latent distribution toward a standard normal prior. 

\subsection{Diffusion Transformer Architecture Overview}

Once the autoencoder is trained, the downstream Diffusion Transformer (DiT) models the latent density $p(\mathbf{Z})$. Rather than standard discrete diffusion, the model adopts Continuous Normalizing Flows parameterized via Optimal Transport Flow Matching (OT-FM)~\cite{lipman2023flow}. Given clean latent data $\mathbf{Z}_1 \sim q(\mathbf{Z})$ and Gaussian noise $\mathbf{Z}_0 \sim \mathcal{N}(\mathbf{0}, \mathbf{I})$, a linear probability path is defined for $t \in [0, 1]$:
\begin{equation}
    \mathbf{Z}_t = (1 - t)\mathbf{Z}_0 + t \mathbf{Z}_1,
\end{equation}
from which the vector field used for the diffusion objective is derived:
\begin{equation}
    u_t(\mathbf{Z}_t) = \frac{d\mathbf{Z}_t}{dt} = \mathbf{Z}_1 - \mathbf{Z}_0.
\end{equation}
The DiT denoiser $u_\theta(\mathbf{Z}_t, t)$ is thus trained via mean-squared error regression against the target vector field:
\begin{equation}
    \mathcal{L}_{\text{DiT}}(\theta) = \mathbb{E}_{t, \mathbf{Z}_0, \mathbf{Z}_1} \left[ \left\| u_\theta(\mathbf{Z}_t, t) - (\mathbf{Z}_1 - \mathbf{Z}_0) \right\|_2^2 \right].
\end{equation}
During sampling, an ODE solver integrates the vector field from $t=0$ to $t=1$, generating a clean latent $\hat{\mathbf{Z}}_1$, which is subsequently passed to the frozen decoder $d_\psi$ to yield the final atomic structure $(\hat{\mathbf{R}}, \hat{\mathbf{A}}, \hat{\mathbf{L}}, \hat{\mathbf{F}})$.

\subsection{The Architectural Ablation Ladder}
To assess whether the VAE module can be further compressed, we design five distinct architectural regimes, summarized in Table~\ref{tab:model_architectures}.

\begin{table*}[ht]
\centering
\small
\caption{\textbf{Architectural specifications and parameter counts across the ablation hierarchy.} All configurations maintain multi-head attention mechanisms with proportional feed-forward dimension ($d_{\text{ffn}}$) expansion ratios ($4 \times d_{\text{model}}$).}
\label{tab:model_architectures}

\begin{tabular}{lcccccr}
\toprule
\textbf{Configuration} & \textbf{Layers ($L$)} & $\bm{d_{\text{model}}}$ & $\bm{d_{\text{ffn}}}$ & $\bm{n_{\text{head}}}$ & $\bm{d_x}$ & \textbf{Parameters} \\
\midrule
\textbf{Default (baseline)} & 8 & 512 & 2048 & 8 & 8 & 51M    \\
\textbf{VAE-A8}  & 4 & 256 & 1024 & 4 & 8 & 6.5M  \\
\textbf{VAE-A4}  & 4 & 256 & 1024 & 4 & 4 & 6.5M  \\
\textbf{VAE-A2}  & 4 & 256 & 1024 & 4 & 2 & 6.5M  \\
\textbf{VAE-B}   & 4 & 128 & 512  & 2 & 2 & 1.65M  \\
\bottomrule
\end{tabular}
\end{table*}

    \textbf{Default (baseline)}: The full-scale baseline proposed by Joshi et al.~\cite{joshi2025adit}, with an 8-layer encoder and decoder, $d_{\text{model}} = 512$, and latent dimension $d_x = 8$. 
    \par
     \textbf{VAE-A\{2,4,8\}}: Halves the depth ($L=4$) and hidden dimension ($d_{\text{model}} = 256$), resulting in an approximately $8\times$ parameter reduction (6.5M parameters). Furthermore, to evaluate the impact of the autoencoder's critical information bottleneck, the latent dimension $d_x$, three variants were tested, ranging from $d_x=8$ to $d_x=2$.
     \par
     \textbf{VAE-B}: An even more compact autoencoder with $L=4$, $d_{\text{model}} = 128$, and $d_x = 2$, yielding a lightweight $1.65\text{M}$ parameter footprint (over $30\times$ reduction relative to the baseline).

\subsection{Downstream DiT Coupling}
When pairing the ablated autoencoders with the DiT denoiser, the denoiser's input feature dimension $d_x$ is strictly matched to the autoencoder's latent bottleneck dimension. In all experiments, the DiT denoiser is held fixed using ADiT's DiT-B configuration (approximately 130M parameters) to ensure that any observed generative discrepancies arise solely from latent expressivity rather than diffusion denoiser capacity.  

\subsection{Dataset and Training}

\par
In accordance with ADiT~\cite{joshi2025adit}, each VAE configuration was trained on a joint corpus comprising molecular (QM9) and crystalline material (MP20) datasets, as follows:
\par
    \textbf{QM9 Dataset}: 134,000 stable organic small molecules composed of CHONF atoms with up to 9 heavy atoms~\cite{ramakrishnan2014qm9}. Models are evaluated on atom-type match rate and coordinate RMSD for 3D conformer reconstruction, and on chemical validity for downstream non-periodic molecule generation.
\par
    \textbf{MP20 Dataset}: 45,000 periodic inorganic bulk crystals from the Materials Project~\cite{jain2013materials}, testing the autoencoder's ability to retain periodic lattice geometry alongside coordinate spaces.
\par    
Models were trained across 8 NVIDIA V100 GPUs using PyTorch Lightning with Distributed Data Parallelism (DDP) and mixed precision for 1,000 epochs.

\section{Results}
\subsection{Autoencoder Reconstruction Performance}
We first set out to investigate whether downscaled autoencoders can accurately reconstruct 3D geometries and atomic identities. Table~\ref{tab:vae_reconstruction} reports the validation match rates and positional root mean square deviation (RMSD) across both benchmarks.

\begin{table*}[!tb]
  \centering
  \small
  \caption{\textbf{Reconstruction fidelity of ablated VAE models on QM9 and MP20.}
    Match rate denotes the fraction of reconstructed structures where all atom
    types match ground truth; RMSD (\AA) measures the atom coordinate alignment
    errors.}
  \label{tab:vae_reconstruction}
  \begin{tabular*}{\textwidth}{@{\extracolsep{\fill}} c c c c c @{}}
    \toprule
    & \multicolumn{2}{c}{\textbf{QM9 (Molecules)}} & \multicolumn{2}{c}{\textbf{MP20 (Crystals)}} \\
    \cmidrule(lr){2-3}\cmidrule(lr){4-5}
    \textbf{Configuration}
      & \textbf{Match Rate (\%)} & \textbf{Pos.\ RMSD (\AA)}
      & \textbf{Match Rate (\%)} & \textbf{Pos.\ RMSD (\AA)} \\
    \midrule
    \textbf{Default} & 97     & 0.0399 & 88.60 & 0.0239 \\
    \textbf{VAE-A8}  & 97.65  & 0.0795 & 77.88 & 0.0664 \\
    \textbf{VAE-A4}  & 94.79  & 0.0908 & 74.73 & 0.1599 \\
    \textbf{VAE-A2}  & 38.04  & 0.2418 & 23.95 & 0.4065 \\
    \textbf{VAE-B}   & 0.20   & 0.4214 & 0.88  & 0.4229 \\
    \bottomrule
  \end{tabular*}
\end{table*}

From Table~\ref{tab:vae_reconstruction}, we observe that the original VAE proposed by Joshi and coworkers (Default) achieves a match rate of 97\% for QM9 molecules and 88.6\% for MP20 crystals. In both cases, the RMSD was below 0.04 \AA{}, indicating accurate reconstruction at the atomic level. Our downscaling experiments revealed that the VAE-A8 (6.5M) setup retains exceptional reconstruction fidelity on QM9, achieving a 97.65\% match rate and a low 0.08 \AA{} RMSD, while maintaining a 77.88\% match rate on MP20. Interestingly, while the molecular match rate remains comparable to the baseline, the crystal match rate retains 88\% of the baseline value---a 12\% relative reduction attributable to the increased complexity of encoding and decoding periodic lattices. The results also indicate that the 51M parameter budget of the original model contains substantial parameter redundancy, allowing it to be trimmed down to an eighth of the size, especially when molecules are considered. However, further reduction, as shown by VAE-B (1.65M), results in sharp performance degradation, which is compounded by the severe latent bottleneck ($d_x=2$). 
\par
Furthermore, these results confirm that the latent bottleneck plays a critical role in autoencoder fidelity and, consistent with Joshi et al.~\cite{joshi2025adit}, show that the latent space can be compressed to $d_x = 4$ while maintaining stable performance. As shown in Table~\ref{tab:vae_reconstruction}, VAE-A8 and VAE-A4 exhibited very similar molecular reconstruction accuracy, with match rates of 97.65\% and 94.79\%, respectively. For crystals, the observed match rates were 77.88\% and 74.73\%, indicating that halving the latent dimensionality is well tolerated during reconstruction. However, constricting it further to $d_x = 2$ severely degrades accuracy, as shown in Table~\ref{tab:vae_reconstruction}. Moving from VAE-A4 to VAE-A2 caused the match rate to drop from 94.79\% to 38.04\% for QM9 molecules, and from 74.73\% to 23.95\% for crystals, highlighting the essential role of sufficient latent capacity in preserving atomic context. Overall, we find that simultaneously reducing the hidden dimension, number of attention heads, layer depth, and latent bottleneck to $d_x=4$ preserves approximately 98\% of the baseline match rate for molecules and 84\% for crystals.

% --- Figure 1 with row labels ---
\begin{figure*}[!tb]
  \centering
  \begin{tikzpicture}
    \node[anchor=south west,inner sep=0] (img) at (0,0)
      {\includegraphics[width=0.86\textwidth]{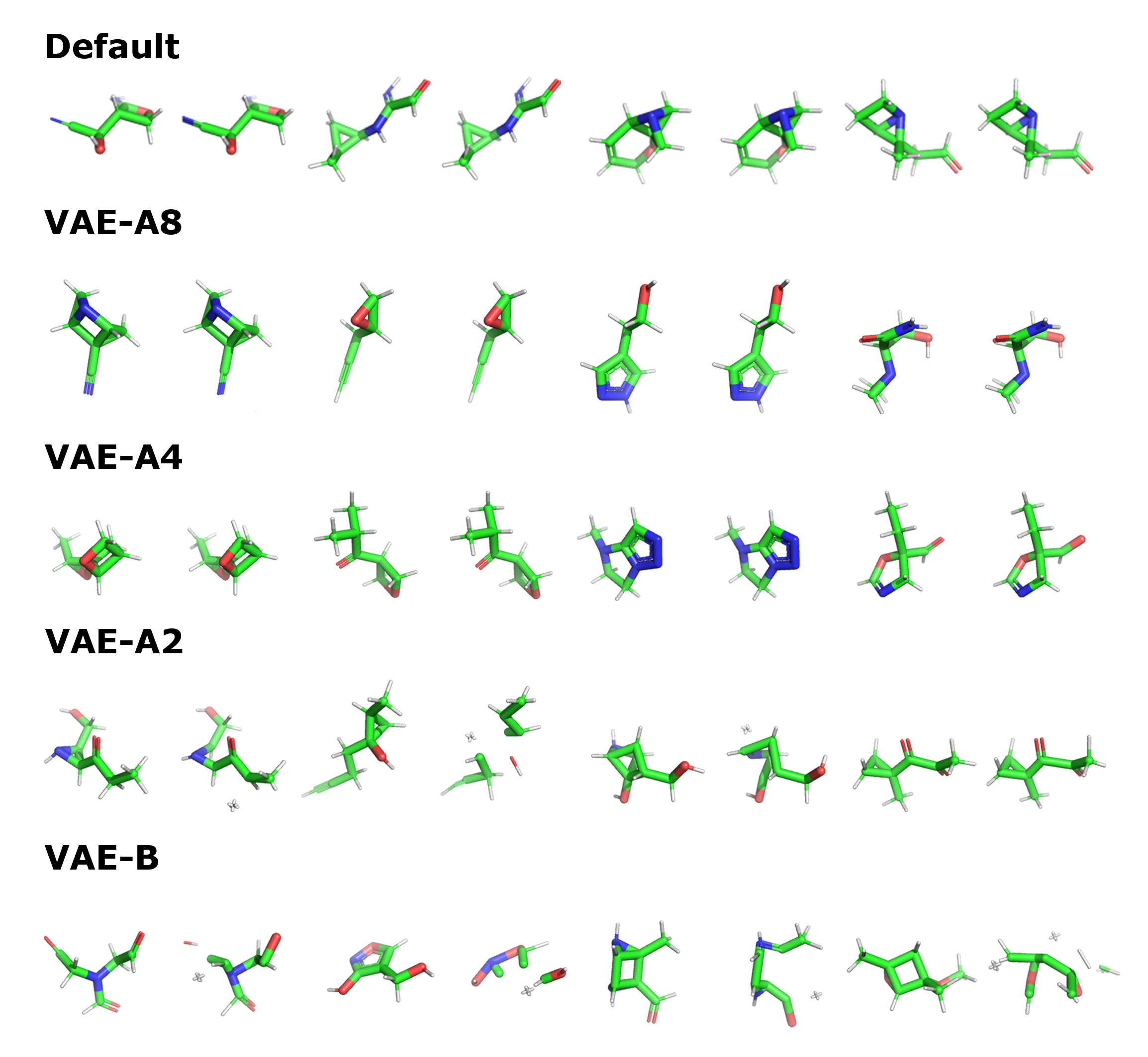}};
    \begin{scope}[x={(img.south east)},y={(img.north west)},
                  every node/.style={anchor=east,font=\small\bfseries,color=labblue}]
      \node at (-0.015, 0.90) {Default};
      \node at (-0.015, 0.70) {VAE-A8};
      \node at (-0.015, 0.50) {VAE-A4};
      \node at (-0.015, 0.30) {VAE-A2};
      \node at (-0.015, 0.10) {VAE-B};
    \end{scope}
  \end{tikzpicture}
  \caption{\textbf{Qualitative comparison of QM9 molecular reconstructions across the VAE ablation ladder.} Each row corresponds to a model configuration (Default, VAE-A8, VAE-A4, VAE-A2, and VAE-B) and displays four representative pairs, with the ground-truth conformer on the left and its VAE reconstruction on the right. We observe that while VAE-A8 and VAE-A4 closely preserve 3D geometry and atomic identities, compressing the bottleneck to $d_x=2$ (VAE-A2 and VAE-B) leads to visible structural failures in the reconstruction.}
  \label{fig:fig1}
\end{figure*}

Figure~\ref{fig:fig1} illustrates representative reconstructions from the QM9 dataset. In each row, the original molecule is shown on the left, with its reconstructed structure on the right, visually confirming that both VAE-A8 and VAE-A4 faithfully recover 3D molecular geometries. 

\subsection{Downstream Generative Dynamics with DiT}

We then evaluated how latent compression affects downstream molecular and crystal generation. We report the performance of the coupled DiT models in Table~\ref{tab:dit_generation}.

\begin{table*}[!tb]
  \centering
  \small
  \caption{\textbf{Downstream generative performance of Diffusion Transformers
    trained on ablated VAE latents.} MP20 crystal generation evaluated across
    composition, structural, and overall validity; QM9 evaluated on chemical
    validity, uniqueness, novelty, and atomic connectivity.}
  \label{tab:dit_generation}
  \begin{tabular*}{\textwidth}{@{\extracolsep{\fill}} l r r r @{}}
    \toprule
    \textbf{Metric} & \textbf{DiT+VAE-A8} & \textbf{DiT+VAE-A4} & \textbf{DiT+Default} \\
    \midrule
    \multicolumn{4}{l}{\textit{\textbf{MP20 Crystals (Periodic)}}} \\
    Loss ($\mathcal{L}_{\text{DiT}}$) $\downarrow$ & \textbf{0.7900} & 1.0304 & 2.1160 \\
    Composition Validity $\uparrow$ & \textbf{89.10\%} & 88.30\% & 87.50\% \\
    Structural Validity $\uparrow$   & 97.90\% & 92.00\% & \textbf{99.70\%} \\
    Overall Valid Rate $\uparrow$    & \textbf{87.10\%} & 80.90\% & \textbf{87.20\%} \\
    Uniqueness Rate $\uparrow$       & 99.31\% & \textbf{99.75\%} & 99.66\% \\
    \midrule
    \multicolumn{4}{l}{\textit{\textbf{QM9 Molecules (Non-periodic)}}} \\
    Loss ($\mathcal{L}_{\text{DiT}}$) $\downarrow$ & \textbf{0.6377} & 0.7417 & 0.6523 \\
    Chemical Valid Rate $\uparrow$   & 82.30\% & 90.60\% & \textbf{92.30\%} \\
    Unique Rate $\uparrow$           & \textbf{100.00\%} & 99.78\% & \textbf{100.00\%} \\
    Novelty Rate $\uparrow$          & \textbf{100.00\%} & 99.78\% & \textbf{100.00\%} \\
    All Atoms Connected $\uparrow$   & 99.88\% & \textbf{100.00\%} & 99.89\% \\
    Steric Clash Free $\uparrow$     & 99.64\% & \textbf{100.00\%} & 99.78\% \\
    InChI Convertible $\uparrow$     & 99.51\% & \textbf{100.00\%} & 99.89\% \\
    Bond Angles Valid $\uparrow$     & \textbf{100.00\%} & 99.67\% & 99.67\% \\
    \bottomrule
  \end{tabular*}
\end{table*}

On MP20 crystals, the VAE-A8 configuration achieves an overall validity rate of 87.10\%, virtually matching the 51M baseline (87.20\%), while outperforming the baseline in composition validity ($89.10\%$ vs $87.50\%$). Furthermore, the flow-matching loss on the VAE-A8-coupled denoiser is substantially lower ($\mathcal{L}_{\text{DiT}} = 0.7900$ versus $2.1160$), indicating that the compact latent space provides a smoother optimization landscape for the DiT denoiser. The VAE-A4 configuration achieves an overall validity rate of 80.9\%, retaining approximately 93\% of the baseline performance, while composition validity remains high across both VAE-A8 (89.1\%) and VAE-A4 (88.3\%) relative to the baseline (87.5\%). Structural validity and uniqueness are likewise preserved in the downscaled models. These trends align with the VAE reconstruction results, indicating that over 90\% of generative validity is preserved even after a 50\% reduction in layer depth, attention heads, and hidden dimension. 
\par
For QM9 molecules, the VAE-A4 model achieves 90.60\% validity, substantially outperforming the VAE-A8 model (82.30\%) and nearly closing the gap to the 51M baseline (92.30\%). This suggests that while $d_x=8$ achieves slightly higher reconstruction match rates (97.65\% vs.\ 94.79\%), its 8-dimensional continuous latent space may be over-parameterized, making the vector field harder for the diffusion denoiser to learn. Compressing to $d_x=4$ constrains the latent distribution, simplifying diffusion while retaining sufficient expressive power for 100\% steric clash-free, InChI-convertible molecular conformers. Again, even in the worst-case scenario, nearly 90\% of baseline chemical validity is preserved after an eight-fold reduction in VAE parameter count. 

% --- Figure 2 with group labels ---
\begin{figure*}[!tb]
  \centering
  \begin{tikzpicture}
    \node[anchor=south west,inner sep=0] (img) at (0,0)
      {\includegraphics[width=0.72\textwidth]{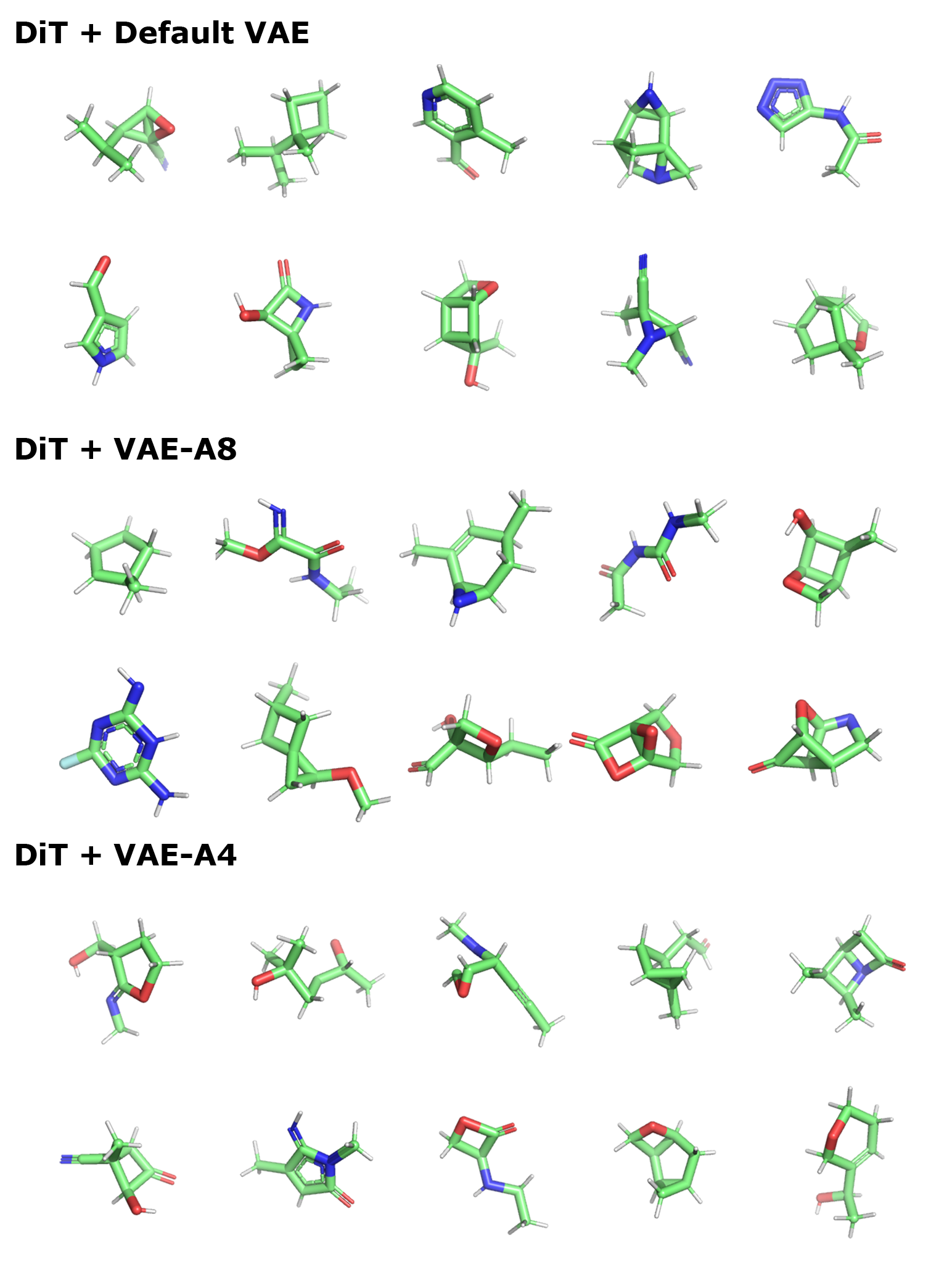}};
    \begin{scope}[x={(img.south east)},y={(img.north west)},
                  every node/.style={anchor=east,align=right,font=\small\bfseries,color=labblue}]
      \node at (-0.02, 0.83) {DiT +\\Default VAE};
      \node at (-0.02, 0.50) {DiT +\\VAE-A8};
      \node at (-0.02, 0.17) {DiT +\\VAE-A4};
    \end{scope}
  \end{tikzpicture}
  \caption{\textbf{Non-periodic molecules generated by the fixed-size DiT coupled with different VAE configurations.} Ten randomly sampled conformers are shown for \textbf{DiT + Default VAE} (top), \textbf{DiT + VAE-A8} (middle), and \textbf{DiT + VAE-A4} (bottom). Both ablated configurations produce diverse chemical structures comparable to the baseline model.}
  \label{fig:fig2}
\end{figure*}

Figure~\ref{fig:fig2} shows molecules sampled by the DiT and decoded by the different VAEs; structures decoded by VAE-A8 and VAE-A4 are chemically plausible and visually comparable to those produced by the 51M-parameter baseline. To assess whether VAE compression yields practical inference gains on consumer hardware, we benchmarked end-to-end sampling and
maximum-batch capacity on a single 16\,GB NVIDIA RTX 5060 Ti GPU. Although pruning the autoencoder from 51M to 6.5M parameters accelerates the isolated decoding pass by $4.7\times$--$6.2\times$ (e.g., from $0.276\text{ s}$ to $0.057\text{ s}$ for $1,000$ QM9 molecules at batch size $100$), the 100-step iterative ODE denoising inside the fixed
130M-parameter DiT accounts for over $99.8\%$ of total runtime. Similarly, under maximum-batch memory saturation, peak VRAM is dominated by the DiT stream and its diffusion process. VAE-A8 matches the baseline's maximum QM9 batch size ($5,632$ molecules), while VAE-A4 ($d_x=4$) provides only an increase to $6,016$ molecules ($+6.8\%$, yielding $5,431$ valid molecules in $1,237\text{ s}$ against the $5,228$ in $1,158\text{ s}$ for the baseline; and $8,576$ versus $8,064$ on MP20). Consequently, downscaling the VAE alone does not yield substantial end-to-end inference speedups or memory savings when paired with a full-scale
DiT.

This highlights a broader architectural implication, however. Because the autoencoder exerts a measurable impact on downstream generative quality while accounting for only a small fraction of actual computational expenditure, these findings raise the question of whether a separate VAE is strictly necessary for transformer-based all-atom molecular diffusion. Rather than investing training overhead and representation risk into a separate latent encoder, a promising alternative is to eliminate the autoencoder altogether and perform diffusion directly in the native data space (i.e., jointly over 3D Cartesian coordinates and discrete atomic
identities). Consistent with this view, recent work in structural biology demonstrates the viability of latent-free generation; notably, Jing et al.~\cite{jing2026prodit} introduced ProDiT, a multimodal Diffusion Transformer that operates directly on continuous 3D coordinates and discrete sequence tokens without a latent bottleneck. We then foresee a scenario where the next generation of molecular generative models could operate directly in the atom type- and coordinate-space rather than operating in the latent space. 

\section{Conclusion}

In this work, we investigated the autoencoder compression frontier in all-atom diffusion transformers. By systematically ablating VAE parameter capacity and latent bottleneck dimensions on QM9 molecules and MP20 crystals, we demonstrated that transformer-based autoencoders can be pruned from 51M to 6.5M parameters with acceptable loss in structural validity. Crucially, we verified that this compression causes no substantial downstream performance loss on the fixed-size diffusion module. Furthermore, we observed that constricting the ablated VAE's latent dimension to $d_x=4$ yields higher non-periodic generation validity than $d_x=8$. These results show that LDM-based molecular generative pipelines are not critically bound to VAE depth, opening avenues to streamline model architectures and enable lightweight, high-throughput generative modeling in structural biology and structure-based drug design.

Beyond these specific results, validating compact machine learning architectures carries practical implications for rapidly expanding computational fields such as structural biology. Given that many biological systems of interest involve targets or complexes comprising thousands of atoms, efficient conditional molecular generators are essential; downscaled architectures offer a promising solution by constraining parameter counts and mitigating overfitting. 

Additionally, pruning an autoencoder by nearly an order of magnitude reduces memory overhead during the VAE stage of \emph{de novo} generation, even though this stage accounts for a small percentage of total sampling time. While this observation motivates exploring alternative diffusion-based molecular generation paradigms that forego explicit VAE compression, maximizing model compression nonetheless lowers the hardware barrier to entry. Whereas training full-scale architectures often demands enterprise-grade GPU clusters, lightweight regimes allow resource-constrained research centers to train, fine-tune, and deploy domain-specific models at a substantially lower hardware expense. 

\section{Acknowledgments}
The authors thank FAPESP for the financial support for this project through grants 2013/07600-3, 2023/07746-0, 2024/04805-8, and 2025/07922-8. This study was financed in part by the Coordenação de Aperfeiçoamento de Pessoal de Nível Superior -- Brasil (CAPES) -- Finance Code 001. The authors also gratefully acknowledge the National Laboratory for Scientific Computing (LNCC/MCTI, Brazil) for providing the computational resources of the Santos Dumont HPC facility (\url{http://sdumont.lncc.br}).

\bibliographystyle{IEEEtran}
\bibliography{references_arxiv}

\end{document}